\documentclass[11pt,a4paper]{article}
\usepackage[utf8]{inputenc}
\usepackage[T1]{fontenc}
\usepackage[margin=1in]{geometry}
\usepackage{amsmath,amssymb,graphicx,array,float}
\usepackage{lmodern}
\usepackage{booktabs,tabularx}
\usepackage{caption}
\usepackage{ragged2e}
\usepackage{url}
\usepackage[hidelinks]{hyperref}
\newcolumntype{L}[1]{>{\RaggedRight\arraybackslash}p{#1}}
\newcolumntype{C}[1]{>{\Centering\arraybackslash}p{#1}}
\newcolumntype{Y}{>{\Centering\arraybackslash}X}
\renewcommand{\arraystretch}{1.28}
\graphicspath{{plain_loss_curves/}}

\title{Fine-Tuning GridSFM Efficiently\\[0.4em]
\large Feed-forward low-rank adaptation for AC optimal power flow}
\author{Ninad Sonawane \qquad Shireen Kudukkil Manchingal\\[0.6em]
\normalsize Seiole Labs}
\date{September 2026}

\begin{document}
\maketitle

\begin{abstract}

Grid foundation models offer reusable representations for power-system optimization, but deploying them across diverse networks requires affordable adaptation. Full fine-tuning updates the entire model for each specialization, creating a barrier to maintaining models for many grids. We investigate low-rank adaptation (LoRA) as a parameter-efficient fine-tuning alternative, using GridSFM-Open as a case study. On a 6,470-bus benchmark, the tested LoRA adapters train only 0.94--3.65\% of the resulting model's parameters and reduce mean generation-cost error by approximately 60\% relative to the frozen pretrained model, with gains extending to held-out contingencies. These findings show that substantial per-grid improvement is possible through small parameter updates and support a shared backbone with grid-specific adapters as a promising route toward real-world deployment.

\end{abstract}


\section{Introduction}

Electricity grids are becoming more demanding to operate. Renewable generation, distributed energy resources and electric vehicles introduce greater variability and bidirectional power flows, while AI data centres add concentrated demand. These changes increase the need for frequent redispatch, contingency assessment and rapid operational decisions, placing greater demands on the computational tools supporting grid operation.

A central optimization problem underlying these decisions is alternating-current optimal power flow (AC-OPF): determining generator dispatch and network operating states that minimize generation cost while satisfying power-balance equations, voltage limits, generator capabilities and transmission constraints. Its nonlinear, nonconvex structure makes repeated solutions challenging, particularly for large networks and extensive contingency studies. The computational burden arises from both the complexity of individual problems and the number of operating scenarios that must be assessed \cite{r1,r4}.

Early approaches learned network-specific mappings from demand to dispatch, including DeepOPF for DC-OPF and the AC-OPF framework of Zamzam and Baker \cite{r11,r12}. Physics-informed methods incorporated electrical equations into training, while graph neural networks explicitly represented network connectivity; OPF-HGNN, for example, investigated generalization across topologies \cite{r13}.

Grid foundation models extend this direction by learning reusable representations from diverse networks. The GridFM concept proposes a shared foundation for multiple power-system applications \cite{r3}; recent implementations include GENCO, spanning power flow, OPF and state estimation, and Microsoft's GridSFM, which focuses on AC-OPF \cite{r14,r1}. GridSFM uses network structure, electrical attributes and operating conditions to predict voltage magnitudes, phase angles and generator dispatch. Its whitepaper describes an approximately 15-million-parameter Open model and a larger Premier model. These models provide rapid surrogate predictions that can support solver workflows; predictions alone do not certify a feasible or optimal solution. This study investigates adaptation of the publicly available GridSFM-Open model.

\subsection{Adaptation across networks}

For grid foundation models, transfer across networks changes the optimization problem itself. Electrical laws remain the same, but connectivity, impedances, equipment ratings, generation portfolios and demand distributions determine different feasible operating regions and optimal dispatch decisions. Geography and infrastructure development influence these characteristics, while outages and network upgrades introduce further changes within an individual system. Consequently, training across diverse grids does not guarantee adequate performance on every unseen network.

GridSFM's published results illustrate this adaptation gap. On the unseen 6,470-bus benchmark, its authors report generation-cost MAPE decreasing from 13.99\% under zero-shot evaluation to 1.12\% after full fine-tuning on 1,000 scenarios \cite{r1}. They interpret this transfer as evidence that pretraining provides reusable physical structure that can be adjusted to a network's scale and operating conditions. These findings support adaptation from a shared foundation. Whether every unseen grid requires fine-tuning remains open, as does the extent to which adaptation is recalibration.

This result motivates a practical question: how much of the pretrained model must change to recover useful performance on a new grid? Full fine-tuning updates the entire model for each specialization, creating recurring training and model-management costs across networks and operating regimes. We investigate LoRA as a parameter-efficient alternative. LoRA freezes the pretrained weights and learns compact, low-rank updates to selected weight matrices \cite{r2}. Our study applies these updates to GridSFM's feed-forward layers and examines how adapter rank and training-data availability affect target-grid accuracy and generalization to held-out contingencies.

LoRA adapters offer three potential advantages for grid foundation models:

\begin{itemize}
\item \textbf{More affordable adaptation.} Training a small fraction of the model's parameters can reduce resource requirements, making adaptation more accessible on limited hardware.
\item \textbf{Flexible specialization.} Small adapters can be exchanged for different grids, operating conditions or AC-OPF applications, such as cost prediction and solver warm starts, while retaining a shared base model.
\item \textbf{Modular development.} Adapters are compact add-ons that can be combined with other fine-tuning approaches when investigating further improvements in accuracy and physical consistency.
\end{itemize}

\section{Methodology}

We reproduce the fine-tuning setup used by the GridSFM authors on GridSFM-Open v1.1, substituting LoRA adapters on feed-forward layers for full-parameter fine-tuning. The underlying low-rank method applies to dense layers generally, although this study targets only the selected FFN weights. The reviewed implementation is branch \texttt{feature/lora-ffn-adapters} at commit \texttt{1e5e3a1} \cite{r10}.

\subsection{Nomenclature}

Fulltop denotes the intact target topology; N-1 denotes the dataset's single-line-contingency variant. A training graph is one operating scenario. Rank $r$ controls each adapter's matrix factorization; FFN denotes a feed-forward network. MAPE is mean absolute percentage error in generation cost, and MAE is mean absolute error in a predicted state variable. Full FT means all-parameter fine-tuning, and OPF means optimal power flow.

\subsection{FFN LoRA adaptation}

For a frozen linear projection, LoRA adds a trainable low-rank update:

\[
h = W_0x+b_0+\frac{\alpha}{r}BAx
\]

Here $W_0$ is $n\times m$, $A$ is $r\times m$, $B$ is $n\times r$, and $b_0$ is frozen. We set $\alpha=r$ and dropout to zero; Kaiming-uniform $A$ and zero-initialized $B$ preserve the pretrained output at initialization \cite{r2,r10}. Each projection adds $r(m+n)$ trainable parameters and limits the rank of its update, not that of the pretrained weight.

GridSFM's eight GridBlocks each have a two-projection FFN for seven node types: bus, generator, load, shunt, AC branch, transformer branch and cycle. We adapt both $128\to512$ and $512\to128$ projections for every type and block, totaling 112 matrices. All other weights remain frozen.

The 112 target projections require

\[
N_{\mathrm{adapter}}=8\times7\times2\times r(128+512)=71{,}680r
\]

\begin{table}[htbp]
\centering
\caption{Reported FFN adapter parameters. Share is trainable parameters divided by total parameters including the adapter.}
\label{tab:parameters}
\begin{tabularx}{0.78\linewidth}{|Y|Y|Y|}
\hline
\textbf{Rank} & \textbf{Trainable parameters} & \textbf{Share of total} \\ \hline
2 & 143,360 & 0.94\% \\ \hline
4 & 286,720 & 1.86\% \\ \hline
8 & 573,440 & 3.65\% \\ \hline
\end{tabularx}
\end{table}

Table~\ref{tab:parameters} uses a static backbone count of 15,148,227 to calculate adapter shares; Appendix A gives the accounting. The deployed checkpoint count remains unverified.

\subsection{Training data}

The target is OPFData's pglib\_opf\_case6470\_rte network, identified as held out from pretraining in the GridSFM whitepaper \cite{r1,r5}. We use 10, 100, 500 and 1,000 fulltop training graphs. These are scenario counts for one network, not counts of independent grids. Fulltop validation and testing each contain 750 graphs; an additional 750 N-1 graphs are held out for testing.

After adaptation, fulltop evaluation measures generalization to unseen scenarios from the target domain. N-1 evaluation tests transfer to the contingency variant of that same network. It is a meaningful topology-perturbation test, but it is not evidence of general out-of-distribution performance.

\subsection{Data partition and optimization protocol}

From the provided data split, we use up to 1,000 fulltop graphs for training, 750 fulltop graphs for validation and a separate 750 fulltop graphs for testing. Across the training-size sweep, the validation and test sets remain fixed at 750 graphs rather than shrinking with the training set. This limits additional sampling noise in comparisons among the 10-, 100-, 500- and 1,000-graph configurations.

\begin{table}[htbp]
\centering\small
\caption{Documented training recipe used to interpret the supplied results.}
\label{tab:protocol}
\begin{tabularx}{\linewidth}{|L{0.25\linewidth}|X|}
\hline
\textbf{Setting} & \textbf{Value} \\ \hline
Backbone and adaptation & GridSFM-Open v1.1; FFN-only; frozen base \\ \hline
Rank and scaling & $r = 2, 4, 8$; $\alpha = r$; dropout = 0 \\ \hline
Training scenarios & 10, 100, 500, 1,000 fulltop graphs \\ \hline
Validation scenarios & 750 fulltop graphs \\ \hline
Test scenarios & 750 fulltop and 750 held-out N-1 graphs \\ \hline
Duration and seed & 8 epochs; batch size 4; seed 42 \\ \hline
Optimizer & AdamW; cosine LR $10^{-3}$ to $10^{-5}$; weight decay 0 \\ \hline
Checkpoint selection & Minimum composite fulltop validation loss \\ \hline
Device setting & CUDA; one NVIDIA L4 GPU \href{https://www.nvidia.com/en-in/data-center/l4/}{[hardware reference]} \\ \hline
\end{tabularx}
\end{table}

The training loader applies synthetic perturbations with probability 0.30. Its four modes are voltage squeeze, thermal bottleneck, angle tightening and capacity-aware load spike, with respective sampling weights 0.25, 0.20, 0.20 and 0.35. Perturbed examples receive negative feasibility labels by construction. These are heuristic training labels, not certificates from a successful infeasibility proof, and follow the GridSFM fine-tuning recipe.

Unperturbed validation and test graphs receive positive feasibility labels in the reviewed loader. Training and validation loss therefore reflect different example distributions. This matters when interpreting the gap between the curves and when assessing the classification metric reported with the state and cost errors.

\subsection{Evaluation and evidence provenance}

Predicted and reference generation costs use the same cost coefficients. We report mean and maximum per-graph absolute percentage error:

\[
\mathrm{APE}_i=100\frac{|\widehat C_i-C_i|}{\max(C_i,1)},\qquad \mathrm{MAPE}=\frac{1}{n}\sum_{i=1}^{n}\mathrm{APE}_i
\]

Here $\widehat C_i$ is predicted cost, $C_i$ is reference cost and $n$ is the split size; Appendix C reports quartiles. State MAEs cover $P_g$, $Q_g$, $V$ and $\theta$, using per-unit values except radians for angle.

\section{Results}

\subsection{Optimization trajectories across the sweep}

\begin{figure}[H]\centering
\includegraphics[width=0.88\linewidth]{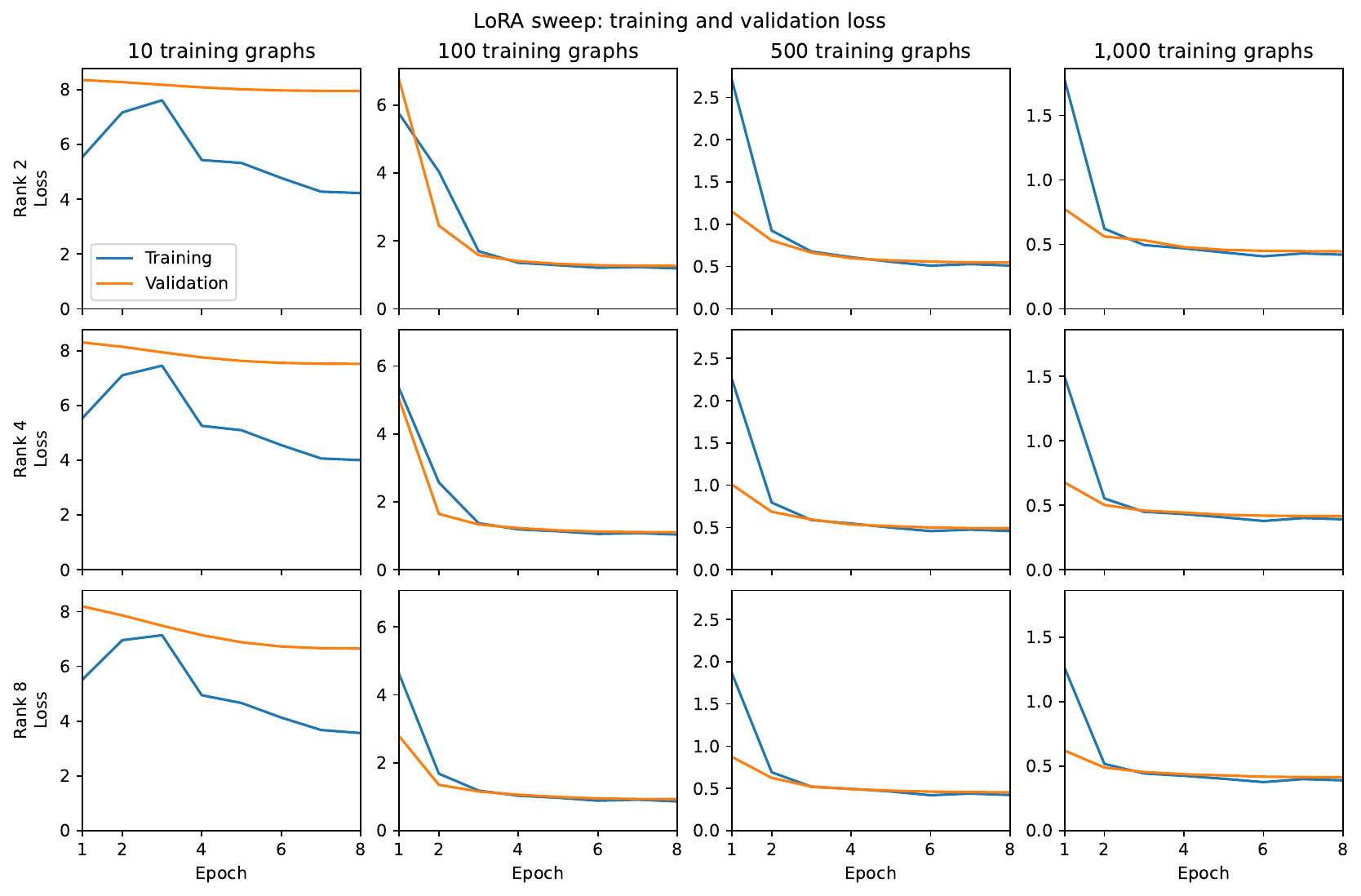}

\caption{Actual training and validation loss for ranks 2, 4 and 8 (rows) and 10, 100, 500 and 1,000 fulltop training graphs (columns), over eight epochs. Blue is training and orange is validation. Vertical scales differ across panels. Reproduced without alteration from all\_ranks\_loss.pdf in the supplied plain\_loss\_curves results.}
\label{fig:losses}\end{figure}

The 10-graph settings show an initial rise in training loss followed by a decline, while validation loss remains substantially higher. With 100, 500 and 1,000 graphs, the curves show rapid early reductions and much closer training--validation trajectories. At larger data sizes, the lower composite losses support successful optimization of the training recipe. They must be read alongside the test metrics below: improved composite loss does not consistently translate into improved generation-cost error.

\clearpage
\subsection{Cost accuracy across rank and training data}

\begin{table}[H]
\centering
\footnotesize
\setlength{\tabcolsep}{3pt}
\setlength{\extrarowheight}{0pt}
\renewcommand{\arraystretch}{1.12}

\begin{tabularx}{\textwidth}{@{}lcrYYYY@{}}
\toprule
\multicolumn{7}{@{}l}{\textbf{A. Cost accuracy across rank and training-set size}} \\
\addlinespace[4pt]
& & & \multicolumn{2}{c}{\textbf{Fulltop test}} &
\multicolumn{2}{c}{\textbf{N-1 test}} \\
\cmidrule(lr){4-5}\cmidrule(l){6-7}
\textbf{Model} &
\shortstack{\textbf{Training}\\\textbf{scenarios}} &
\shortstack{\textbf{Trainable}\\\textbf{parameters}\\\textbf{(share of total)}} &
\shortstack{\textbf{MAPE} $\downarrow$\\(\%)} &
\shortstack{\textbf{Max APE} $\downarrow$\\(\%)} &
\shortstack{\textbf{MAPE} $\downarrow$\\(\%)} &
\shortstack{\textbf{Max APE} $\downarrow$\\(\%)} \\
\midrule

Frozen GridSFM & -- & 0 (0.00\%) &
2.419 & 13.145 & 2.469 & 14.309 \\
\midrule

LoRA ($r=2$) & 10 & 143,360 (0.94\%) &
2.679 & \underline{12.788} & 2.732 & \underline{14.061} \\

LoRA ($r=2$) & 100 & 143,360 (0.94\%) &
1.367 & 14.045 & 1.382 & 15.704 \\

LoRA ($r=2$) & 500 & 143,360 (0.94\%) &
0.990 & 14.323 & \underline{0.981} & 15.815 \\

LoRA ($r=2$) & 1,000 & 143,360 (0.94\%) &
\underline{0.984} & 14.705 & \underline{0.981} & 15.550 \\
\midrule

LoRA ($r=4$) & 10 & 286,720 (1.86\%) &
2.914 & \textbf{12.525} & 2.973 & \textbf{13.947} \\

LoRA ($r=4$) & 100 & 286,720 (1.86\%) &
1.230 & 14.259 & 1.246 & 15.786 \\

LoRA ($r=4$) & 500 & 286,720 (1.86\%) &
0.995 & 14.584 & 0.989 & 15.463 \\

LoRA ($r=4$) & 1,000 & 286,720 (1.86\%) &
1.137 & 13.893 & 1.151 & 15.351 \\
\midrule

LoRA ($r=8$) & 10 & 573,440 (3.65\%) &
2.696 & 12.793 & 2.746 & 14.306 \\

LoRA ($r=8$) & 100 & 573,440 (3.65\%) &
1.247 & 14.270 & 1.276 & 15.649 \\

LoRA ($r=8$) & 500 & 573,440 (3.65\%) &
\textbf{0.920} & 14.701 & \textbf{0.914} & 15.786 \\

LoRA ($r=8$) & 1,000 & 573,440 (3.65\%) &
1.244 & 13.949 & 1.259 & 15.653 \\
\bottomrule
\end{tabularx}

\vspace{12pt}

\begin{tabularx}{\textwidth}{@{}lYYYYYYYY@{}}
\toprule
\multicolumn{9}{@{}l}{\textbf{B. State accuracy: adapters trained on 1,000 scenarios}} \\
\addlinespace[4pt]
& \multicolumn{4}{c}{\textbf{Fulltop test}} &
\multicolumn{4}{c}{\textbf{N-1 test}} \\
\cmidrule(lr){2-5}\cmidrule(l){6-9}
\textbf{Model} &
\shortstack{$P_g$\\MAE $\downarrow$\\(p.u.)} &
\shortstack{$Q_g$\\MAE $\downarrow$\\(p.u.)} &
\shortstack{$V$\\MAE $\downarrow$\\(p.u.)} &
\shortstack{$\theta$\\MAE $\downarrow$\\(rad)} &
\shortstack{$P_g$\\MAE $\downarrow$\\(p.u.)} &
\shortstack{$Q_g$\\MAE $\downarrow$\\(p.u.)} &
\shortstack{$V$\\MAE $\downarrow$\\(p.u.)} &
\shortstack{$\theta$\\MAE $\downarrow$\\(rad)} \\
\midrule

Frozen GridSFM &
0.0961 & 0.2320 & 0.0219 & 0.0496 &
0.0937 & 0.2303 & 0.0219 & 0.0505 \\

LoRA ($r=2$) &
0.0505 & 0.0898 & 0.0065 & \textbf{0.0455} &
0.0483 & 0.0891 & 0.0064 & \textbf{0.0465} \\

LoRA ($r=4$) &
\textbf{0.0488} & \underline{0.0883} &
\underline{0.0057} & \underline{0.0457} &
\textbf{0.0465} & \underline{0.0878} &
\underline{0.0057} & \underline{0.0467} \\

LoRA ($r=8$) &
\underline{0.0493} & \textbf{0.0878} &
\textbf{0.0052} & 0.0485 &
\underline{0.0470} & \textbf{0.0877} &
\textbf{0.0052} & 0.0496 \\
\bottomrule
\end{tabularx}

\caption{GridSFM-Open FFN-LoRA results on case6470. Each test split contains 750 scenarios; N-1 was held out during adaptation. Downward arrows indicate lower is better.}
\label{tab:lora-integrated}

\end{table}

The best training size depends on rank. For rank 2, 1,000 graphs gives the lowest fulltop MAPE, while 500 and 1,000 graphs tie on N-1. For ranks 4 and 8, 500 graphs gives the lowest MAPE on both splits. Thus no single training size strictly beats every alternative at every rank. The 500-graph setting is nevertheless the most consistently strong: it is best or tied-best in five of the six rank--split MAPE comparisons and produces the lowest errors in the entire sweep, 0.920\% fulltop and 0.914\% N-1 at rank 8.

\begin{figure}[H]\centering
\includegraphics[width=0.82\linewidth]{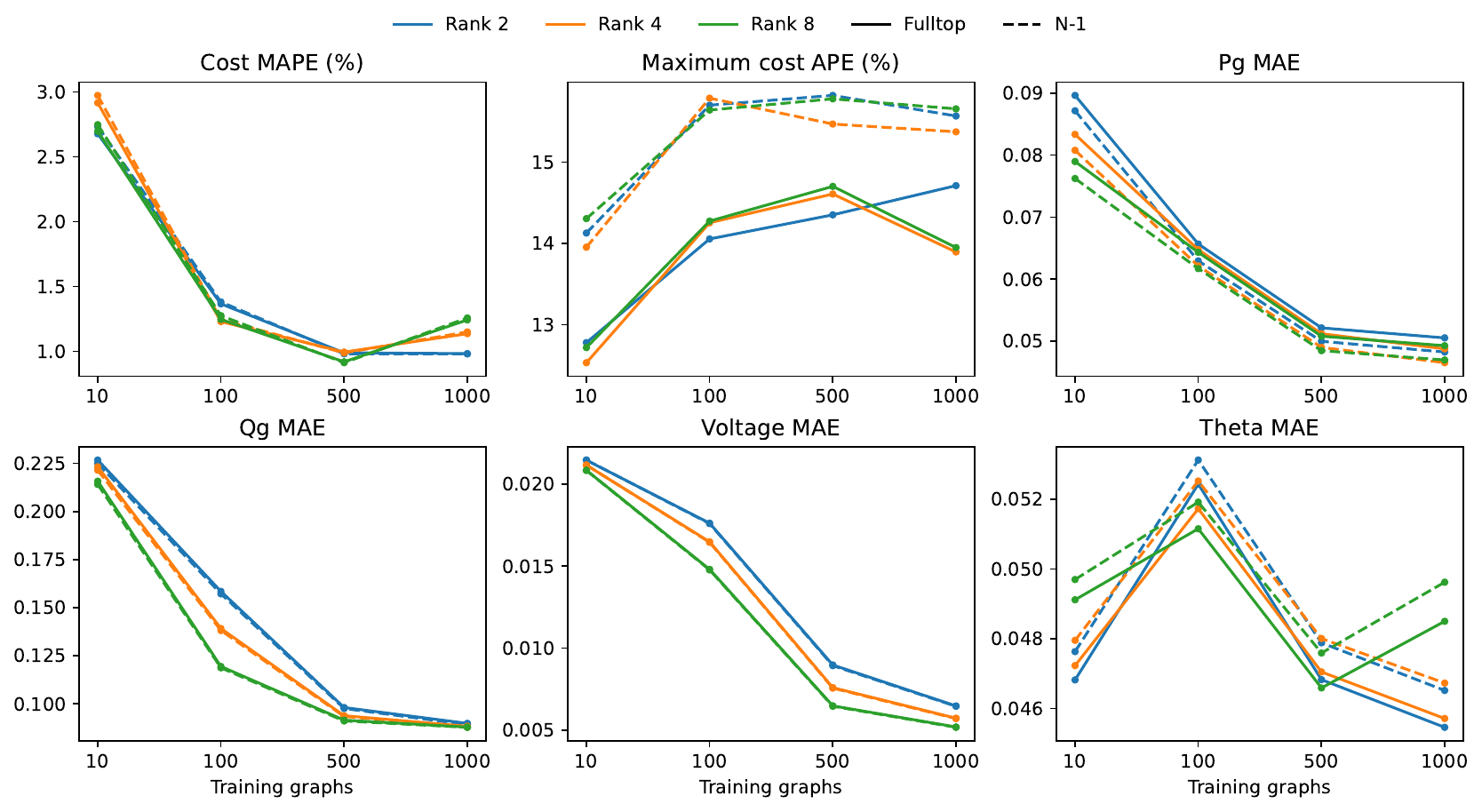}
\caption{Test errors across ranks and training-set sizes. Solid lines show fulltop tests; dashed lines show N-1 tests.}
\label{fig:all-ranks-metrics}
\end{figure}

The relationship with training-set size is non-monotonic. Increasing the budget from 500 to 1,000 graphs changes rank-8 MAPE from 0.920\% to 1.244\% on fulltop and from 0.914\% to 1.259\% on N-1. Rank 4 also worsens on both mean-cost metrics, whereas rank 2 changes little at the displayed precision. More trainable capacity and more training scenarios do not guarantee lower test cost error under this fixed-epoch recipe.

The 10-graph setting gives the lowest maximum APE for every rank on both splits, despite having the highest or near-highest mean errors. Optimizing only the maximum or only the mean would therefore favor different configurations. This trade-off motivates a multi-metric evaluation and the quartile analysis in Appendix C.

N-1 means remain numerically close to fulltop means throughout the sweep. This suggests useful transfer from intact-topology training to the evaluated contingency scenarios. The observation is restricted to case6470\_rte and these particular splits; contingency severity and coverage have not been stratified here.

\subsection{Frozen baseline and adapted state estimates}

With 1,000 training graphs, all ranks improve mean cost and all four reported state MAEs over the frozen model. Rank 2 lowers fulltop cost MAPE by 59.32\% relative to the 2.419\% baseline and N-1 MAPE by 60.27\% relative to the 2.469\% baseline. This is the clearest direct evidence that a small FFN update can improve target-grid predictions.

Different output channels favor different ranks. At 1,000 graphs, rank 8 has the smallest voltage MAE and reactive-generation MAE, while rank 2 has the smallest mean cost and angle errors. Rank 4 has the smallest active-generation MAE. Cost is a nonlinear, coefficient-weighted function of active generation; improvements in an unweighted state MAE need not induce the same ranking in percentage cost error.

Every rank in Table 3 has higher maximum cost error after adaptation. For rank 2, fulltop maximum APE rises from 13.145\% to 14.705\%, and N-1 rises from 14.309\% to 15.550\%. Thus average improvement is not uniform improvement across the test population. The table does not identify whether the same graph is the worst case before and after adaptation; that requires the underlying per-graph records.

\section{Comparative study of fine-tuning and LoRA adapters}

\subsection{What can be compared with full fine-tuning}

GridSFM's published experiments establish that full fine-tuning can improve its held-out case6470 performance \cite{r1}. Table 4 places those published results alongside the present LoRA sweep to show the scale of reported errors. This is a comparison across studies, not a matched ablation.

\begin{table}[htbp]
\centering\small
\caption{Fulltop cost MAPE (\%) across different studies. Published full-FT values are from GridSFM Table 11 \cite{r1}; LoRA values are from the present experiment. Baselines, evaluation conditions and training duration are not matched. Within each row, \textbf{bold} marks the lowest value and \underline{underlining} marks the second lowest.}
\label{tab:published}
\begin{tabularx}{\linewidth}{|Y|Y|Y|Y|Y|}
\hline
\textbf{Training graphs} & \textbf{Published full FT} & \textbf{This study: rank 2} & \textbf{This study: rank 4} & \textbf{This study: rank 8} \\ \hline
10 & \textbf{1.76} & \underline{2.679} & 2.914 & 2.696 \\ \hline
100 & \textbf{0.88} & 1.367 & \underline{1.230} & 1.247 \\ \hline
500 & \textbf{0.75} & 0.990 & 0.995 & \underline{0.920} \\ \hline
1,000 & \underline{1.12} & \textbf{0.984} & 1.137 & 1.244 \\ \hline
\end{tabularx}
\end{table}

The local frozen baseline is approximately 2.42\% fulltop cost MAPE, whereas the published zero-shot value is 13.99\%. The latter is explicitly labeled \emph{cost MAPE}, not maximum APE, in GridSFM Tables 7, 9 and 11 \cite{r1}. The published full-FT experiment also uses a different training duration. We kept the present recipe as close as practical to the published setup, but the studies do not share the same starting conditions and evaluation pipeline. Similar final numbers therefore do not establish that LoRA matches or outperforms full FT.

At 1,000 graphs, the published full-FT results are 1.12\% fulltop and 0.93\% N-1 MAPE \cite{r1}. Our rank-2 values, 0.984\% and 0.981\%, are numerically close but come from the present pipeline.

\subsection{Which rank is most effective}

Rank 2 is attractive at the 1,000-graph budget because it combines the fewest trainable parameters with the lowest mean cost error among those three runs. Rank 8 is attractive at 500 graphs for the lowest observed sweep MAPE. Neither result identifies a universal optimal rank.

\subsection{How much computation can be saved}

The experiment establishes a reduction in trainable parameter count. It does not measure a reduction in peak memory, training time or energy. Freezing the backbone removes its parameter-gradient and optimizer-state updates, but graph activations, propagation, physical-loss calculations and adapter gradients can still dominate memory and runtime. Work on LoRA memory further motivates measuring these costs directly \cite{r9}.

For the derived default backbone, rank 2 has about 99.05\% fewer trainable parameters than all-parameter fine-tuning. This percentage uses the backbone count as denominator and differs from the 0.94\% share of the enlarged model reported in Table 1.

We trained the LoRA adapters on a single NVIDIA L4 GPU. Computational requirements also depend on input-grid size, so a full sweep with matched full-FT runs is still needed before claiming measured memory or runtime savings.

\subsection{Retention and operational usefulness}

Keeping the pretrained weights unchanged allows reversible specialization. It does not guarantee that the active adapter preserves source-domain performance. Language-model studies identify different learning--retention trade-offs for LoRA and full FT, but these must be tested in grid models \cite{r8}. A source-grid test set evaluated before and after adaptation, with the adapter active, is needed to measure forgetting. Disabling the adapter tests reversibility instead.

For a warm-start application, the endpoint is a reliable numerical solution. Predicted cost and state errors are intermediate metrics. A solver study should include feature preparation, inference, conversion, repair, the warm solve, and any failed-attempt cost followed by a cold retry. It should retain consistent tolerances and report success, objective quality and residuals, not only iterations.

A reduction in iterations need not reduce elapsed time, and an increase in iterations need not increase it. Each iteration can have a different cost, while model inference introduces additional work. A useful adapter must improve the prespecified operational endpoint without degrading reliability. No solver acceleration is claimed from the present prediction tables or training curves.

\subsection{Implications for regional grid adaptation}

The study supports a parameter-efficient route for specializing a shared model to one target network. It also makes GridSFM-Open v1.1 more accessible for experimentation: compact adapters permit specialized, compute-conscious adaptation to individual grids while retaining a common backbone.

An India-focused extension could define documented target distributions using suitable network data and operating scenarios, then compare frozen, LoRA and full-FT models on held-out networks and periods. The strongest research direction is to map where a small adapter is sufficient, where it fails, and which physical or structural properties explain that boundary. Geography can motivate the benchmark; the contribution must come from the measurements and resulting insight.

\section{Conclusion}

FFN-only LoRA improves the reported target-grid predictions of GridSFM-Open while training 0.94--3.65\% of the model including the adapter.

The findings also establish limits to simple efficiency narratives. Maximum cost errors worsen at all three ranks with 1,000 graphs; larger rank and lower composite loss do not consistently improve test cost; and an all-positive classification evaluation cannot certify physical feasibility.

The present contribution is a documented method description and an empirical study of restricted FFN updates, not a new LoRA algorithm. It provides evidence that a shared grid model can be specialized through small parameter sets and identifies the metrics that must improve before that specialization can be called computationally or operationally superior. Regional adaptation is a testable extension of this result, and we plan to explore that direction as resources permit.

\appendix

\setcounter{table}{0}\renewcommand{\thetable}{A\arabic{table}}

\section{Parameter accounting and experiment record}

\subsection{Static architecture accounting}

\begin{table}[htbp]
\centering\small
\caption{Derived parameter count for the current default backbone.}
\label{tab:census}
\begin{tabularx}{0.78\linewidth}{|X|>{\RaggedLeft\arraybackslash}p{0.27\linewidth}|}
\hline
\textbf{Component} & \textbf{Parameters} \\ \hline
Hodge features & 3,776 \\ \hline
Input normalization & 190 \\ \hline
Input projections & 13,056 \\ \hline
Block attention & 3,670,016 \\ \hline
Block normalization & 43,008 \\ \hline
Graph message passing & 3,684,352 \\ \hline
FFNs including biases & 7,375,872 \\ \hline
Fusion layers & 279,424 \\ \hline
Prediction heads & 78,533 \\ \hline
\textbf{Total backbone} & \textbf{15,148,227} \\ \hline
\end{tabularx}
\end{table}

This is a derivation from the reviewed default architecture, not a census obtained by loading the experimental checkpoint. FFN entries include biases; the two FFN weight matrices alone contain 7,340,032 parameters. The result is consistent with all three trainable shares in the supplied LaTeX table.

For ranks 2, 4 and 8, adding the adapters gives total counts of 15,291,587, 15,434,947 and 15,721,667. Dividing the trainable count by the respective total yields 0.9375\%, 1.8576\% and 3.6475\%, which round to 0.94\%, 1.86\% and 3.65\%. Relative to full-FT trainable parameters in the derived backbone, the reductions are 99.05\%, 98.11\% and 96.21\%.

The corresponding FP32 adapter tensor payloads are 0.547, 1.094 and 2.188 MiB, computed as parameter count times four bytes. These figures exclude the backbone, serialization metadata, optimizer state, activations and graph data. They should not be substituted for measured training-memory savings.

\subsection{Experiment inventory}

The reported sweep comprises rank r in \{2, 4, 8\} crossed with training size n in \{10, 100, 500, 1000\}. Configuration names in the reviewed branch follow model/examples/lora\_case6470\_rank\{r\}\_n\{n\}.yaml. Both FFN projections use \ensuremath{\alpha} = r and dropout zero; other backbone parameters are frozen. The associated parameter targets follow blocks.\{block\}.ffn.\{node\_type\}.0 and .2.

Figures 1 and 2 show the aggregate training-loss and metric curves

\section{Reproducibility and evaluation extensions}

\subsection{Records required to reproduce the reported runs}

Each released run should retain the base-checkpoint identifier and hash, adapter hash, configuration, executable commit, data-cache hash and split graph IDs. It should include the best validation epoch, all epoch metrics, exact component-loss weights, component normalization, graph preprocessing, numerical precision, random seed and software versions. These records would resolve the gap between the current code recipes and the archived figures and tables.

The CUDA recipes specify eight epochs, batch size four, AdamW with betas 0.9 and 0.999, epsilon \ensuremath{10^{-8}}, zero weight decay and gradient clipping at 5. The learning rate decays by optimizer-step cosine from \ensuremath{10^{-3}} to \ensuremath{10^{-5}}. Gradient accumulation is one; the loader uses zero workers, no persistent workers, no pinned memory and no dropped final batch. The reported device is one NVIDIA L4 GPU; observed wall-clock and memory measurements are not present in the supplied experimental evidence.

\subsection{Evaluation records needed for stronger conclusions}

Release a per-graph file containing graph ID, predicted and reference cost, cost APE, state errors, feasibility label and score, and physical residuals. Include maximum and aggregate nodal power imbalance, generator-bound violations, voltage violations, thermal overloads and applicable angle-limit violations in explicit units. Record the per-unit base and angle-reference handling. Cases excluded by any evaluator mask should be counted and explained.

To test parity with full FT, rerun the frozen model, LoRA and full FT using one shared evaluator. Include a last-block or head-only baseline so that the comparison distinguishes low rank from simply training fewer parameters. Use several independent training seeds and target networks, with paired evaluation on identical scenarios. Scenario-level resampling can estimate conditional uncertainty within a network; generalization across networks requires independent network-level replication.

For solver use, fix the solver version, linear solver, initialization mapping, stopping criteria and time limit. Record cold and warm results on each same scenario, randomize or alternate timing order, and account for device synchronization and caching. Separate learned feasibility classification from residual checks on the predicted solution and from solver-confirmed outcomes. A failure to converge is not, by itself, proof that the OPF instance is infeasible.

These extensions are a prospective evaluation protocol. They were not performed in the reported rank--data sweep and are not included in its numerical claims. The actual measured evidence remains the supplied training curves and tables analyzed in Sections 3 and 4.

\setcounter{table}{0}\renewcommand{\thetable}{C\arabic{table}}
\section{Cost-error sweep and quartiles}
\label{app:lora-cost-sweep}

We swept LoRA ranks $r\in\{2,4,8\}$ and $N\in\{10,100,500,1000\}$
full-topology training graphs for the case6470 model, using eight epochs and
batch size four. The checkpoint with the lowest validation loss in each run
was evaluated on 750 feasible graphs in each of the full-topology and N--1
test splits; N--1 graphs were held out from training. For each graph, cost
absolute percentage error (APE) was computed as
$100\lvert\hat C-C\rvert/\max(C,1)$, where $\hat C$ and $C$ are predicted
and reference generation costs. Cost MAPE is the mean of these graph-level
APEs, and Max APE is their largest value on a test split.

The lowest full-topology Max APE in the LoRA sweep was $12.52\%$ (about
$13\%$), for rank 4 trained on 10 graphs; its MAPE was $2.91\%$. The
lowest full-topology MAPE was $0.92\%$, for rank 8 trained on 500 graphs,
but that setting had a Max APE of $14.70\%$. Across all swept adapters,
Max APE ranged from $12.52\%$ to $14.70\%$ on full-topology tests and from
$13.95\%$ to $15.82\%$ on N--1 tests. Thus, the roughly $13\%$ figure
describes the best full-topology worst-case result, rather than a bound
over every configuration or test split.

Table~\ref{tab:lora-cost-quartiles} reports the interquartile range of
graph-level cost APE for every setting. Quartiles were calculated with
linear interpolation over each 750-graph test split.

\begin{table}[htbp]
\centering\small
\caption{Interquartile ranges (Q1--Q3) of per-graph cost APE, in percent, for the best-validation LoRA checkpoint in each sweep run. Each test split contains 750 feasible graphs.}
\label{tab:lora-cost-quartiles}
\begin{tabularx}{\linewidth}{|C{0.12\linewidth}|C{0.20\linewidth}|Y|Y|}
\hline
\textbf{Rank} & \textbf{Training graphs} & \textbf{Full-topology Q1--Q3 (\%)} & \textbf{N--1 Q1--Q3 (\%)} \\ \hline
2 & 10    & 1.99--3.31 & 2.08--3.35 \\ \hline
2 & 100   & 0.69--1.78 & 0.69--1.81 \\ \hline
2 & 500   & 0.38--1.27 & 0.39--1.26 \\ \hline
2 & 1,000 & 0.40--1.23 & 0.41--1.24 \\ \hline
4 & 10    & 2.24--3.55 & 2.32--3.59 \\ \hline
4 & 100   & 0.56--1.61 & 0.62--1.63 \\ \hline
4 & 500   & 0.39--1.25 & 0.41--1.25 \\ \hline
4 & 1,000 & 0.55--1.48 & 0.57--1.49 \\ \hline
8 & 10    & 2.01--3.34 & 2.11--3.37 \\ \hline
8 & 100   & 0.55--1.65 & 0.62--1.68 \\ \hline
8 & 500   & \textbf{0.34--1.11} & \textbf{0.36--1.15} \\ \hline
8 & 1,000 & 0.62--1.61 & 0.62--1.61 \\ \hline
\end{tabularx}
\end{table}

\end{document}